\documentclass[sigconf,nonacm]{acmart}
\setkeys{acmart.cls}{balance=false}
\usepackage{placeins}
\usepackage{float}
\usepackage{stfloats}

\fancypagestyle{preprint}{%
  \fancyhf{}%
  \fancyfoot[C]{\footnotesize\thepage}%
}

\usepackage{balance}

\begin{document}
\title{When Does Agentic Video Understanding Help Livestream Product QA?}

\author{Yangjian Chen}
\affiliation{\institution{Kuaishou Technology}\city{Hangzhou}\country{China}}
\email{chenyangjian@kuaishou.com}
\author{Xing Gao}
\correspondingauthor
\affiliation{\institution{Kuaishou Technology}\city{Hangzhou}\country{China}}
\email{shishan05@kuaishou.com}
\author{Libin Ma}
\affiliation{\institution{Kuaishou Technology}\city{Hangzhou}\country{China}}
\email{mada03@kuaishou.com}
\author{Baokun Pan}
\affiliation{\institution{Kuaishou Technology}\city{Hangzhou}\country{China}}
\email{panbaokun@kuaishou.com}

\begin{abstract}
Product question answering in long-form shopping livestreams requires linking a host’s statements to the items they describe. An automatic speech recognition (ASR) transcript may capture the requested fact while leaving the product ambiguous. Comparing a video agent with transcript retrieval alone leaves open how much the agent gains from seeing the products and how much it gains from deciding where to look next. We introduce Livestream Product QA, a benchmark of 401 open-ended questions from 167 shopping livestreams, with each fact in a reference answer linked to its product and supporting video intervals. We add frames to a fixed set of retrieved transcript passages, then compare one-shot clip selection with agentic search under the same 32-frame cap. We also evaluate the visual policies on LVBench and LongVideoBench. When the transcript leaves the product ambiguous, frames improve product identification more than answer accuracy. Across all three models, agentic search yields its largest gain over one-shot selection when the requested detail must be seen. For Gemini 3.1 Pro Preview, accuracy improves by 4.02 percentage points when the transcript alone suffices and by 15.12 points when the answer depends on a visible detail, at a similar additional cost of about 20,000 estimated tokens per question.
\end{abstract}
\makeatletter\global\let\@keywords\@keywords\makeatother

\maketitle
\thispagestyle{preprint}
\pagestyle{preprint}

\section{Introduction}
Queries over long videos often focus on only a brief relevant clip. Locating this segment constitutes a core challenge in long-video question answering~\cite{lvbench,nextgqa}. In shopping livestreams, the same host may demonstrate multiple similar products and revisit one of them later~\cite{gpub}. Even retrieving a sentence describing a product attribute often fails to disambiguate which product the host refers to.

\begin{figure}[t]
\centering
\includegraphics[width=\columnwidth]{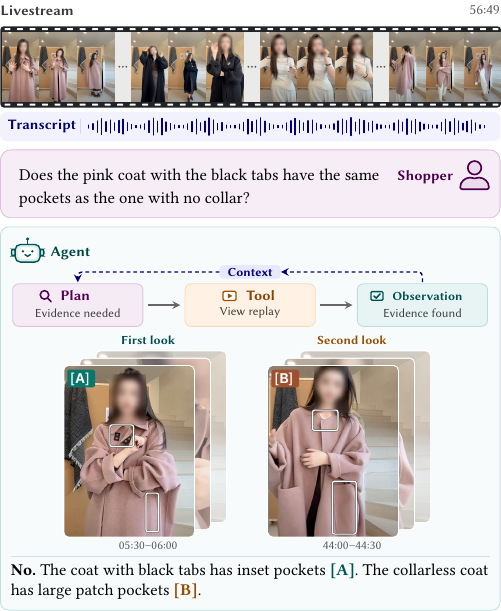}
\caption{Two views support a product comparison. The coat with black tabs has inset pockets (A), while the collarless coat has large patch pockets (B).}
\Description{A shopper asks whether two pink coats have the same pockets. The diagram illustrates two successive searches of the replay. View A shows the black collar tabs and an inset pocket. View B shows the collarless neckline and a large patch pocket.}
\label{fig:motivation}
\end{figure}

What the camera provides depends on the host’s verbal content. When the host describes a feature without naming the item on the screen, a frame can provide the missing reference. For a query about a feature that the host never mentions, visual observation of that feature itself becomes necessary. In Figure~\ref{fig:motivation}, the shopper asks whether two pink coats have the same pockets. While their collars serve to distinguish the coats, viewing only one collar is insufficient to support the comparison. Consequently, identifying a product within a replay~\cite{gpub} and retrieving footage that supports an answer~\cite{nextgqa} can require different views of the same item.

Transcript retrieval can locate the host's explanation within a long live stream~\cite{livelong}. Video agents may examine a clip and leverage visual observations to determine where to explore next~\cite{wangagent,vca}. Several clips selected in advance may already contain all items required for a comparison. Repeated searching incurs extra token overhead~\cite{save}, but gives the model the opportunity to discover details absent from the initial selection. An accuracy improvement over transcript retrieval alone cannot disentangle how much of the gain arises from visual evidence of the products versus letting the model decide what to do after its first look.

\begin{figure}[!h]
\centering
\includegraphics[width=\columnwidth]{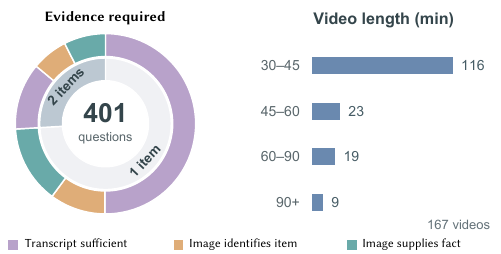}
\caption{Composition of Livestream Product QA. The inner ring groups questions by the number of products involved, and the outer ring shows the evidence required within each group. The bars show the distribution of livestream durations.}
\label{fig:evidence-needs}
\Description{The inner ring splits 401 questions by product count. The outer ring divides each group by evidence need. Four horizontal bars count videos lasting 30 to under 45, 45 to under 60, 60 to under 90, and at least 90 minutes. Counts are 116, 23, 19, and 9, respectively, totaling 167 videos.}
\end{figure}

We construct Livestream Product QA by linking each fact in a reference answer to the product it describes and the video intervals that support it. Building on temporal evidence annotations in grounded video QA~\cite{nextgqa}, we distinguish three cases: the transcript alone suffices, the image identifies the product, or the image supplies the requested fact (Figure~\ref{fig:evidence-needs}). Within each group, we first hold the retrieved transcript passages fixed and measure the effect of adding uniformly sampled frames. We then compare two ways of selecting footage under the same 32-frame cap. One-shot retrieval can select several intervals in advance. With agentic search, the model can use what it sees to choose another interval, revisit the transcript, or answer. We run both comparisons on Gemini 3.1 Pro Preview~\cite{gemini}, Qwen3.8-27B~\cite{qwen}, and Gemma 4 31B IT~\cite{gemma} and report the additional token cost of agentic search.

Three main contributions are as follows:
\begin{itemize}
\item Agentic search yields its largest accuracy gain over one-shot retrieval on questions that require a visible detail. This trend holds across all three models. Under the 32-frame cap, Gemini achieves a 15.1 percentage point improvement over pre-selecting all clips on these questions, compared with a 4.0 point gain for questions answerable from the transcript alone. The estimated overhead is around 20k tokens per question in both cases.
\item Among the 401 questions, only 86 require visual details. Nevertheless, these questions contribute roughly four-fifths of each model’s total accuracy gain when uniformly sampled frames are appended to retrieved transcripts. When the host describes a fact without specifying the target product, adding frames improves product identification more than answer accuracy.
\item We introduce \emph{Livestream Product QA}, a benchmark of 401 open-ended questions from 167 shopping livestreams. For each query, we annotate the product it concerns and the intervals that support it. This design enables separate evaluation of product identification and answer correctness, and verifies whether the retrieved footage corresponds to the claimed product.
\end{itemize}

\section{Related Work}

\textbf{Livestream and e-commerce benchmarks.}
LiveLongBench evaluates long-context understanding of livestream transcripts~\cite{livelong}, while LiViBench covers multimodal interactions in livestreams~\cite{livibench}. E-commerce video benchmarks also cover short product videos~\cite{evads} and reasoning across videos~\cite{adseek}. Within a single livestream, GPUB links catalog products to the intervals in which they are demonstrated~\cite{gpub}. \emph{Livestream Product QA} evaluates open-ended questions about products in a long-form shopping livestream. A question may ask about an attribute of one item or compare two items demonstrated at different points in the same replay.

\textbf{Grounded video question answering.}
NExT-GQA pairs answers with supporting video intervals and shows that a model can answer correctly even when it localizes the evidence poorly~\cite{nextgqa}. In shopping livestreams, the validity of a citation also depends on which product it shows. For a comparison, footage that establishes an attribute of one item can leave the corresponding attribute of the other item unresolved. \emph{Livestream Product QA} links each requested fact to its product and supporting intervals, so that each side of a comparison can be checked against its own evidence.

\textbf{Agentic video search and inference cost.}
Long-video QA systems can index video content for later retrieval~\cite{fanagent,drvideo} or use observations from one clip to guide subsequent searches~\cite{wangagent,vca,dvd}. VideoMind links specialized LoRA modules for temporally grounded reasoning~\cite{videomind}, while LongVideoAgent divides the task among multiple agents~\cite{longvideoagent}. LongVT trains a model to call video tools during reasoning~\cite{longvt}. AdSeek studies active evidence search across e-commerce videos~\cite{adseek}, while SAVE evaluates the inference cost of complete agentic policies~\cite{save}. We examine the cost and accuracy of further search within a single shopping replay, where one-shot retrieval can already select several clips. Under a common frame cap, we compare the additional tokens used by agentic search with its gain in answer accuracy, distinguishing questions for which the transcript alone suffices from those that require visual evidence to identify a product or establish an attribute.

\section{Livestream Product QA}
\textbf{Task and annotations.}
Livestream Product QA contains 401 open-ended questions about 167 shopping livestreams. Of these, 116 last from 30 to under 45 minutes, while 28 run for at least an hour, including nine that reach 90 minutes or more (Figure~\ref{fig:evidence-needs}). Each question concerns one product or asks for a comparison between two products in the same replay. For each fact in the reference answer, we record which product it describes and which replay intervals support it. For a comparison, we annotate the evidence for each product separately. If the host demonstrates the same attribute of a product several times, more than one interval can support that fact.

\textbf{Evidence requirements.}
We first check whether the timestamped transcript produced by automatic speech recognition (ASR) contains enough information to answer the question. If the retrieved passages omit the requested detail, we examine the transcript of the annotated interval to see whether retrieval missed relevant evidence. We manually checked the evidence labels against the livestream footage and transcripts. The transcript alone suffices for 249 questions. For another 66, the host states the requested fact, but the viewer needs the image to identify the product being discussed. The remaining 86 require the viewer to see the requested detail itself. A question falls in this last group even when the image is also needed to identify the product.

\textbf{Scoring.}
We evaluate every policy on all 401 questions and score answer correctness and product identification separately. An answer is correct only if it gives all the facts requested. Product identification records whether the response identifies the item or, for a comparison, both items named or described in the question. A response can therefore identify the right products and still give an incorrect comparison. Models also cite supporting evidence for their answers. For comparisons, each citation is checked against the claim it supports about the corresponding product.

\section{Experiments}
\subsection{Experimental setup}
\begin{table*}[!t]
\caption{Answer accuracy on the 401 questions in Livestream Product QA. Entries give correct answers (accuracy in \%). Bold marks the best of the five per-question policies within each model.}
\label{tab:main}
\centering
\begin{tabular*}{\textwidth}{@{\extracolsep{\fill}}llrrr@{}}
\toprule
Condition & Available evidence or operation & Gemini 3.1 Pro Preview & Qwen3.8-27B & Gemma 4 31B IT \\
\midrule
T1 & Initial transcript retrieval & 173 (43.14) & 171 (42.64) & 169 (42.14) \\
TA & Up to three transcript retrievals & 243 (60.60) & \textbf{230 (57.36)} & 209 (52.12) \\
VU & 32 uniform frames & 238 (59.35) & 213 (53.12) & 210 (52.37) \\
VR & One search over one or more intervals & 240 (59.85) & 216 (53.87) & 211 (52.62) \\
VA & Agentic search (search again or stop) & \textbf{269 (67.08)} & 225 (56.11) & \textbf{236 (58.85)} \\
\midrule
PI & Retrieve from a prebuilt product index & 171 (42.64) & 125 (31.17) & 153 (38.15) \\
\addlinespace[2pt]
Oracle-T & Transcript in verified intervals & 309 (77.06) & 296 (73.82) & 300 (74.81) \\
Oracle-V & Transcript and frames in verified intervals & 385 (96.01) & 342 (85.29) & 346 (86.28) \\
\bottomrule
\end{tabular*}
\end{table*}

\begin{table*}[!b]
\caption{Effect of adding 32 uniformly sampled frames (VU) to the retrieved transcript (T1) on Livestream Product QA. Cells give correct counts (group accuracy in \%). Bold marks the largest gain in each metric for each model. $\Delta$ is in percentage points.}
\label{tab:vision}
\centering\small
\setlength{\tabcolsep}{2pt}
\begin{tabular*}{\textwidth}{@{\extracolsep{\fill}}llrrrrrrrrr@{}}
\toprule
 & & \multicolumn{3}{c}{Gemini} & \multicolumn{3}{c}{Qwen} & \multicolumn{3}{c}{Gemma} \\
\cmidrule(lr){3-5}\cmidrule(lr){6-8}\cmidrule(l){9-11}
Evidence group & Metric & T1 & VU & $\Delta$ & T1 & VU & $\Delta$ & T1 & VU & $\Delta$ \\
\midrule
Transcript sufficient ($n=249$) & Answer & 140 (56.2) & 144 (57.8) & +1.6 & 135 (54.2) & 137 (55.0) & +0.8 & 128 (51.4) & 132 (53.0) & +1.6 \\
 & Product ID & 236 (94.8) & 246 (98.8) & +4.0 & 236 (94.8) & 237 (95.2) & +0.4 & 237 (95.2) & 241 (96.8) & +1.6 \\
\addlinespace[3pt]
Image identifies item ($n=66$) & Answer & 26 (39.4) & 32 (48.5) & +9.1 & 26 (39.4) & 32 (48.5) & +9.1 & 28 (42.4) & 32 (48.5) & +6.1 \\
 & Product ID & 46 (69.7) & 59 (89.4) & \textbf{+19.7} & 45 (68.2) & 57 (86.4) & \textbf{+18.2} & 50 (75.8) & 56 (84.8) & \textbf{+9.1} \\
\addlinespace[3pt]
Image supplies fact ($n=86$) & Answer & 7 (8.1) & 62 (72.1) & \textbf{+64.0} & 10 (11.6) & 44 (51.2) & \textbf{+39.5} & 13 (15.1) & 46 (53.5) & \textbf{+38.4} \\
 & Product ID & 63 (73.3) & 79 (91.9) & +18.6 & 65 (75.6) & 76 (88.4) & +12.8 & 69 (80.2) & 74 (86.0) & +5.8 \\
\bottomrule
\end{tabular*}
\end{table*}

\textbf{Inputs and models.}
The model receives the shopper's question, the timestamped ASR transcript, and access to replay frames under the assigned policy. It identifies the product, answers, and cites observed evidence. Catalog IDs and reference answers are used for scoring. Only the oracle conditions receive the verified intervals. We compare the same policies on Gemini 3.1 Pro Preview~\cite{gemini}, Qwen3.8-27B~\cite{qwen}, and Gemma 4 31B IT~\cite{gemma}. Across all models and policies, Qwen3.5-397B-A17B~\cite{qwen35} evaluates each response against the reference answer~\cite{mtbench}.

\textbf{Policies and controls.}
T1 retrieves transcript passages once. TA can reformulate the query and retrieve up to three times. VU adds 32 uniformly sampled replay frames to the passages retrieved by T1.

One-shot retrieval (VR) selects all viewing intervals in a single request before the model sees any frames. That request can cover several product demonstrations. With agentic search (VA), the model can search the timestamped transcript and inspect frames from a chosen interval. After viewing a clip, it can use what it saw to select another interval, query the transcript again, or answer. Both policies have a cap of 32 frames per question. For each question, we count video and transcript retrieval rounds and sum estimated token use across rounds.

PI builds a product index before receiving questions. Oracle-T and Oracle-V receive the same verified intervals. Oracle-T reads the transcript in those intervals, and Oracle-V can also inspect the frames.

\textbf{Overall results.} Among the five per-question policies, agentic search yields the most correct answers for Gemini (269 of 401) and Gemma (236 of 401). For Qwen, repeated transcript retrieval ranks first (Table~\ref{tab:main}). All three models answer more questions correctly with one planned batch of clips than with the prebuilt product index.

\subsection{What does visual access add?}
With the retrieved transcript held fixed, the 86 questions that require a visible detail account for roughly four fifths of the net gain from adding 32 uniform frames (T1 to VU, Table~\ref{tab:vision}). They account for 55 of 65 additional correct answers for Gemini, 34 of 42 for Qwen, and 33 of 41 for Gemma. Within this group, accuracy rises by 38.4--64.0 percentage points across models. On the 249 questions answerable from the transcript alone, the increase is 0.8--1.6 points.

For the 66 questions where the host states the fact but leaves the product ambiguous, frames help primarily with identifying the item. Product identification improves by 9.1--19.7 points, compared with 6.1--9.1 points for answer accuracy. Gemini identifies the correct product on 59 of 66 questions with frames, up from 46 with the transcript alone, while its count of fully correct answers rises from 26 to 32. The oracle comparison also shows a benefit from visual access. Even at the same verified intervals, all three models answer more questions correctly when frames accompany the transcript. For Qwen, the count rises from 296 to 342 (Table~\ref{tab:main}).

\subsection{When does agentic search pay off?}
\begin{figure}[!t]
\centering
\includegraphics[width=\columnwidth]{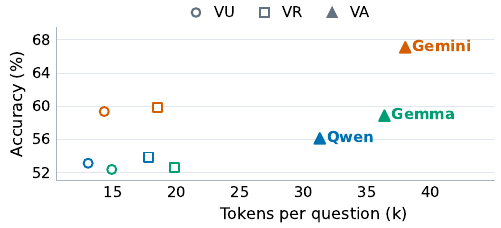}
\caption{At a 32-frame cap, agentic search (VA) has the highest answer accuracy and uses the most estimated tokens per question of the three viewing policies on each model. VU samples frames uniformly. VR selects all clips in advance.}
\Description{Scatter plot of accuracy against thousands of tokens per question. Circles show uniform viewing, squares show one-shot retrieval, and triangles show agentic search. Each model has three points. Agentic search has the highest accuracy and estimated token use for each model.}
\label{fig:cost}
\end{figure}

Under the same 32-frame cap, selecting all clips in advance (VR) yields one to three more correct answers per model than uniform sampling (VU) on Livestream Product QA (Figure~\ref{fig:cost}). Allowing further search (VA) raises accuracy over VR by 7.23 percentage points for Gemini, 2.24 for Qwen, and 6.23 for Gemma. The corresponding increases in estimated tokens per question are 19.50k, 13.51k, and 16.55k (Table~\ref{tab:budget}). VA can use both tools again. For Qwen, mean video rounds rise from 1.00 to 2.50 and transcript retrievals from 1.00 to 2.21. The measured gains therefore reflect the full search policy, including any additional transcript evidence it retrieves.

\begin{table}[htbp]
\caption{One-shot retrieval (VR) and agentic search (VA) on all 401 questions in Livestream Product QA under a 32-frame cap. Tokens and tool rounds are means per question.}
\label{tab:budget}
\centering\small\setlength{\tabcolsep}{2pt}
\begin{tabular*}{\columnwidth}{@{\extracolsep{\fill}}llrrrr@{}}
\toprule
 & & & & \multicolumn{2}{c}{Mean rounds} \\
\cmidrule(l){5-6}
Model & Policy & Correct (\%) & Tokens (k) & Video & Transcript \\
\midrule
Gemini & VR & 240 (59.85) & 18.48 & 1.00 & 1.00 \\
       & VA & 269 (67.08) & 37.98 & 2.72 & 2.13 \\
\addlinespace[2pt]
Qwen   & VR & 216 (53.87) & 17.74 & 1.00 & 1.00 \\
       & VA & 225 (56.11) & 31.25 & 2.50 & 2.21 \\
\addlinespace[2pt]
Gemma  & VR & 211 (52.62) & 19.79 & 1.00 & 1.00 \\
       & VA & 236 (58.85) & 36.34 & 2.84 & 1.91 \\
\bottomrule
\end{tabular*}
\end{table}

Across all three models, the accuracy gain from agentic search over one-shot retrieval is smallest when the transcript alone suffices, larger when the image identifies the product, and largest when the requested detail must be seen (Table~\ref{tab:search-groups}). For Gemini, the gain rises from 4.02 to 9.09 to 15.12 percentage points across these groups, while the additional cost stays between 19.40k and 19.79k estimated tokens per question. Even when the host has already stated the fact, further search improves answer accuracy if the product must be identified visually. The gain is larger again when the footage must supply the fact itself. Gemma and Qwen follow the same ordering, though the differences are smaller for Qwen. On the 86 detail questions, Qwen answers three more questions correctly with agentic search, a gain of 3.49 points.

\begin{table}[htbp]
\caption{Agentic search on Livestream Product QA by evidence need (32-frame cap). Right columns give the change in accuracy and estimated tokens per question from VR to VA.}\label{tab:search-groups}

\centering\small\setlength{\tabcolsep}{0pt}
\begin{tabular*}{\columnwidth}{@{}l*{4}{c}@{}}
\toprule
 & \multicolumn{2}{c}{Correct} & \multicolumn{2}{c}{VA $-$ VR} \\
\cmidrule(lr){2-3}\cmidrule(lr){4-5}
\makebox[.20\columnwidth][l]{Model} & \makebox[.20\columnwidth]{VR} & \makebox[.20\columnwidth]{VA} & \makebox[.20\columnwidth]{Acc. (pp)} & \makebox[.20\columnwidth]{Tokens (k)} \\
\midrule
\multicolumn{5}{@{}l}{\bfseries Transcript sufficient ($n=249$)} \\
Gemini & 151 & 161 & +4.02 & +19.40 \\
Qwen & 148 & 152 & +1.61 & +13.41 \\
Gemma & 141 & 151 & +4.02 & +16.50 \\
\addlinespace[2pt]
\multicolumn{5}{@{}l}{\bfseries Image identifies item ($n=66$)} \\
Gemini & 32 & 38 & +9.09 & +19.50 \\
Qwen & 28 & 30 & +3.03 & +13.63 \\
Gemma & 32 & 36 & +6.06 & +16.60 \\
\addlinespace[2pt]
\multicolumn{5}{@{}l}{\bfseries Image supplies fact ($n=86$)} \\
Gemini & 57 & 70 & \textbf{+15.12} & +19.79 \\
Qwen & 40 & 43 & \textbf{+3.49} & +13.69 \\
Gemma & 38 & 49 & \textbf{+12.79} & +16.66 \\
\addlinespace[2pt]
\multicolumn{5}{@{}l}{\bfseries All questions ($n=401$)} \\
Gemini & 240 & 269 & +7.23 & +19.50 \\
Qwen & 216 & 225 & +2.24 & +13.51 \\
Gemma & 211 & 236 & +6.23 & +16.55 \\
\bottomrule
\end{tabular*}
\end{table}

\subsection{Results on long-video benchmarks}
We compare the same three viewing policies on multiple-choice questions from LVBench~\cite{lvbench} and LongVideoBench~\cite{longvideobench} under the same 32-frame cap. For LongVideoBench, we use all 564 validation questions in the 15--60 minute group. On both benchmarks, most of the gain over uniform sampling comes from selecting clips in advance (Table~\ref{tab:lv}). On LVBench, Gemini's accuracy rises from 65.01\% with uniform frames to 76.74\% with one planned batch and 77.25\% with agentic search. Across all three models, agentic search improves answer accuracy over one-shot retrieval by 0.18 to 0.88 percentage points on these two benchmarks.

\begin{table}[htbp]
\caption{Answer accuracy (\%) at 32 frames on two long-video QA benchmarks. VU samples uniformly, VR selects one batch of clips, and VA can adapt after viewing.}
\label{tab:lv}
\centering\small
\setlength{\tabcolsep}{3pt}
\begin{tabular*}{\columnwidth}{@{\extracolsep{\fill}}lrrr@{}}
\toprule
Model & VU & VR & VA \\
\midrule
\multicolumn{4}{l}{\textbf{LVBench}} \\
Gemini & 65.01 & 76.74 & 77.25 \\
Qwen & 49.45 & 54.74 & 55.21 \\
Gemma & 52.42 & 59.65 & 59.84 \\
\midrule
\multicolumn{4}{l}{\textbf{LongVideoBench Long} ($n=564$)} \\
Gemini & 71.45 & 76.06 & 76.42 \\
Qwen & 57.09 & 61.17 & 61.35 \\
Gemma & 57.62 & 62.77 & 63.65 \\
\bottomrule
\end{tabular*}
\end{table}

\section{Conclusion}
Livestream Product QA links each fact in a reference answer to the product it describes and the video intervals that support it. These annotations allow us to group questions by the evidence they require. We use two comparisons to examine the role of visual evidence within each group: adding frames while holding the retrieved transcript fixed, and allowing the model to continue searching after it has seen an initial batch of clips. On LVBench and LongVideoBench, selecting clips in advance captured most of the accuracy gain over uniform sampling. On shopping livestreams, the benefit of further search varied with what the viewer needed to establish from the footage.

When the host states a fact but leaves its referent unclear, seeing the product helps link the statement to the right item. Under the same frame cap, all three models gained most from agentic search over one-shot clip selection when the requested detail had to be seen, even though the additional token cost was similar across question types within each model.

\balance
\bibliographystyle{ACM-Reference-Format}
\setlength{\bibsep}{1.5pt}
\bibliography{references}

\end{document}